\documentclass[letterpaper]{article} 
\usepackage[preprint]{aaai2027}  
\usepackage[hyphens]{url}  
\usepackage{graphicx} 
\usepackage{natbib}  
\usepackage{caption} 
\usepackage{algorithm}
\usepackage{algorithmic}

\usepackage{newfloat}
\usepackage{listings}
\DeclareCaptionStyle{ruled}{labelfont=normalfont,labelsep=colon,strut=off} 
\floatstyle{ruled}
\newfloat{listing}{tb}{lst}{}
\floatname{listing}{Listing}

\usepackage{booktabs}

\title{Making Sense of Sleep at Home: Staging Sleep on \\Consumer-Grade Wearables from Physiological Foundation Models}
\author{
    Kanami Fukuoka\equalcontrib,
    Shuntaro Suzuki\equalcontrib,
    Komei Sugiura
}
\affiliations{
    Keio University\\
    \{k.fukuoka, shuntaro20021227, komei.sugiura\}@keio.jp

}

\begin{document}

\maketitle

\begin{abstract}
Wearable sleep staging offers a practical alternative to polysomnography (PSG), yet reliable sleep assessment remains challenging. Physiological foundation models (FMs) offer a promising solution, but their diverse pretraining objectives and signal modalities leave their transferability to wearable sleep staging unclear. In this study, we systematically evaluated FMs across four taxonomies (PSG, EEG, PPG, and time-series) to assess their ability to decode clinically defined sleep stages from wearable signals. Our results showed that PSG and time-series FMs consistently achieved macro-F1 scores exceeding 45\%. Notably, PSG FMs demonstrated benefits beyond training from scratch, suggesting that large-scale pretraining captures sleep-relevant representations that are difficult to learn from limited wearable data alone, even without exact modality alignment. These findings highlight the potential of physiological FMs for advancing reliable and accessible wearable sleep assessment.
\end{abstract}

\section{Introduction}
Sleep occupies approximately one-third of the human lifespan and plays a fundamental role in maintaining physiological homeostasis and overall health~\cite{benjafield2019}. 
Accurate sleep assessment is therefore essential for understanding sleep physiology and diagnosing sleep disorders. Among available methods, polysomnography (PSG)~\cite{PSG_survey} remains the clinical gold standard, as it simultaneously records multiple physiological signals including electroencephalography (EEG), electrooculography (EOG), electromyography (EMG), electrocardiography (ECG), and respiratory signals. Recently, PSG foundation models (PSG FMs)~\cite{lee2025} pretrained on cohorts of tens of thousands of individuals have emerged, enabling progress toward efficient, automated sleep assessment across diverse populations. Nevertheless, PSG requires laboratory-based recordings that may disrupt habitual sleep patterns~\cite{perez2020}, while specialized equipment and trained personnel make it costly and resource-intensive, limiting its widespread use~\cite{harrison2021}.

To overcome these limitations, wearable sleep staging~\cite{wearanize, dreamt} has emerged as a convenient alternative to laboratory-based PSG. 
Wearable devices, such as Empatica~\cite{Empatica} and ZMax~\cite{Zmax}, capture physiological signals from various body sites using multiple sensors. 
Commonly measured modalities include photoplethysmography (PPG), accelerometry for actigraphy, and simplified EEG with approximately two to four channels. 
Their relative affordability, ease of use, and suitability for home-based monitoring make them a promising approach to sleep assessment beyond laboratory settings~\cite{de2019}.

Despite these advantages, reliable wearable sleep staging remains challenging, particularly across diverse populations. Leveraging existing physiological foundation models offers a promising approach~\cite{luna, sleepmami}, but mismatches between their supported modalities and wearable signals (e.g., the lack of PPG support in PSG FMs) leave the transferability of their pretrained representations unclear.

In this study, we systematically evaluate physiological foundation models for wearable sleep staging and investigate which pretrained representations generalize effectively to this task. Specifically, we assess the estimation of clinically defined sleep stages from wearable signals using four categories of foundation models: PSG FMs~\cite{sleepmami}, EEG FMs~\cite{luna}, PPG FMs~\cite{pulseppg}, and time-series foundation models (TSFMs)~\cite{moment}. We further examine whether their pretrained representations provide benefits beyond training from scratch and whether representations across model categories offer complementary information. Our results showed that PSG FMs achieved the best decoding performance and the most consistent benefits from pretraining despite incomplete modality alignment, while TSFMs also performed competitively. Furthermore, although representational dissimilarity did not consistently predict fusion benefits, combining selected representations further improved sleep-staging accuracy.
\begin{figure*}[t]
    \centering
    \includegraphics[width=\linewidth]{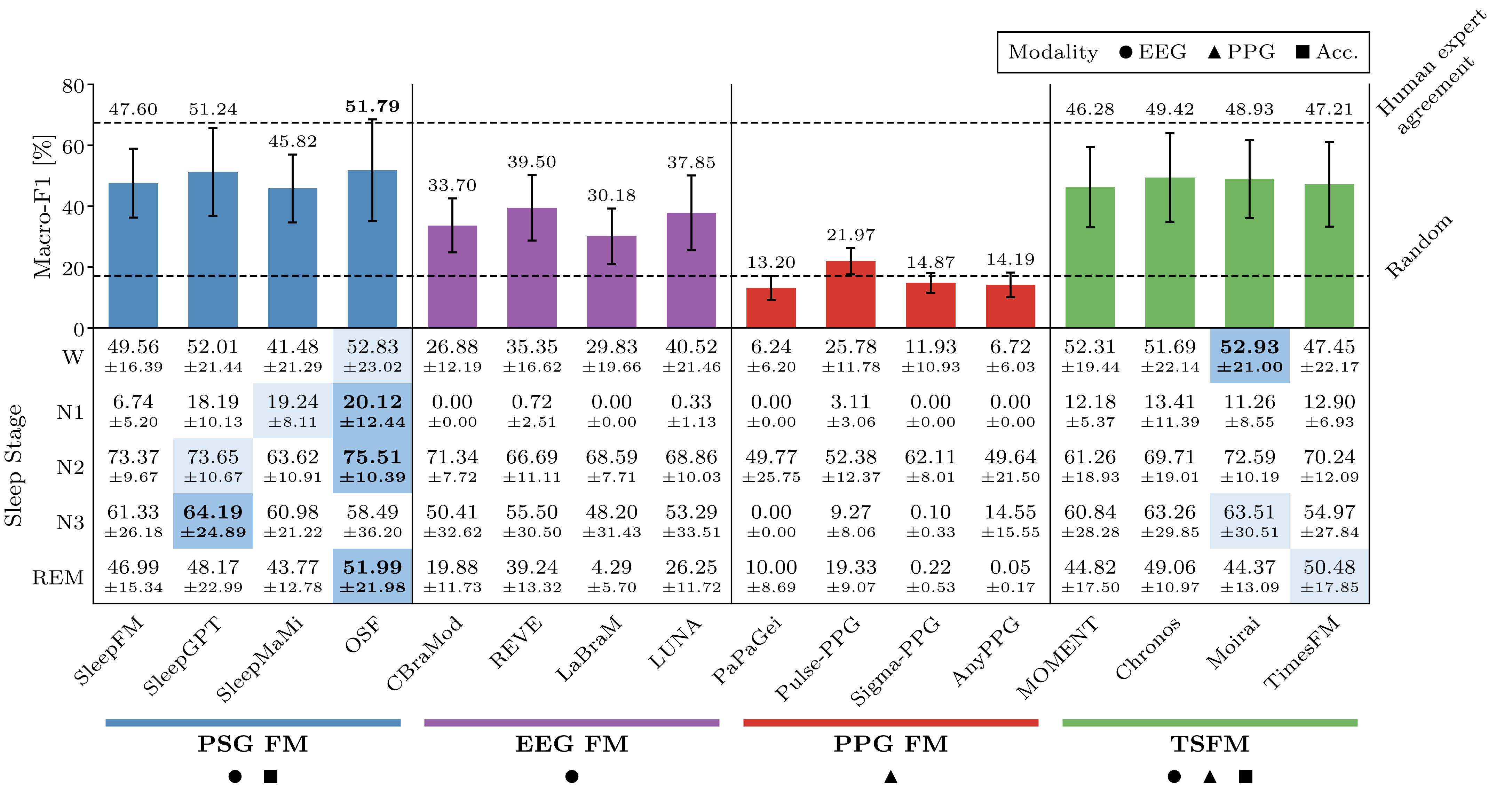}
    \caption{Linear probing performance of physiological foundation models for wearable sleep staging. The bar chart shows macro-F1 scores, while the table reports sleep stage-specific F1 scores (mean ± std.). Dashed lines indicate reference levels for human expert agreement and random prediction. \textbf{Bold} values highlight the best-performing results for each sleep stage.}
    \label{fig:probing_model_comparison}
\end{figure*}

\section{Related Works}
Foundation models for sleep-related physiological signals have been comprehensively reviewed by \citep{lee2025}. 
Among these, PSG FMs~\cite{sleepmami} are particularly relevant to clinical sleep assessment. 
For example, SleepFM~\cite{SleepFM} leverages over 100K hours of PSG recordings and employs contrastive learning across physiological modalities to learn robust, modality-invariant representations. 
Beyond PSG FMs, other physiological foundation models, such as REVE~\cite{reve} (an EEG FM) and Pulse-PPG~\cite{pulseppg} (a PPG FM), have also demonstrated utility in sleep-related monitoring tasks.
However, the input modalities and recording configurations of these models do not fully align with those used in wearable sleep staging, leaving it unclear which pretrained representations can be effectively transferred to this task.
\section{Experimental Setup}


To evaluate the effectiveness of pretrained physiological foundation models for wearable sleep staging, we investigate the following three research questions:

\begin{itemize}
    \item \textbf{Q1:} Which physiological foundation models transfer effectively to wearable sleep staging?
    \item \textbf{Q2:} Does large-scale pretraining yield representations that cannot be readily learned from limited wearable data?
    \item \textbf{Q3 :} Are representations from different foundation models complementary?
\end{itemize}

\paragraph{Dataset.}

To evaluate wearable sleep staging against clinically defined sleep stages, we used the Wearanize+ dataset~\cite{wearanize}, which comprises simultaneous PSG and wearable recordings from 96 healthy participants during overnight sleep. 
Each recording was independently annotated by two scorers based solely on PSG signals, following the American Academy of Sleep Medicine (AASM) standard~\cite{aasm}, with five sleep stages (Wake, N1, N2, N3, and REM) assigned to 30-second windows. 
For wearable sleep staging, we used six channels recorded by the ZMax wearable device~\cite{Zmax}: infrared rPPG (one channel), triaxial acceleration (x, y, z) for actigraphy (three channels), and frontal EEG corresponding to F7 and F8 (two channels)~\cite{nuwer2018}.

\paragraph{Pre-processing.}

All wearable signal channels were resampled to 128 Hz and band-pass filtered between 0.5 and 40 Hz using a fourth-order Butterworth filter. 
To mitigate the influence of outliers, robust normalization was applied using the median and interquartile range (IQR). 
The dataset was then split into training, validation, and test sets at a ratio of 6:1:1, ensuring no subject overlap across splits. 
The resulting sets comprised 72, 12, and 12 subjects, respectively.

\begin{figure*}[t]
    \centering
    \includegraphics[width=0.9\linewidth]{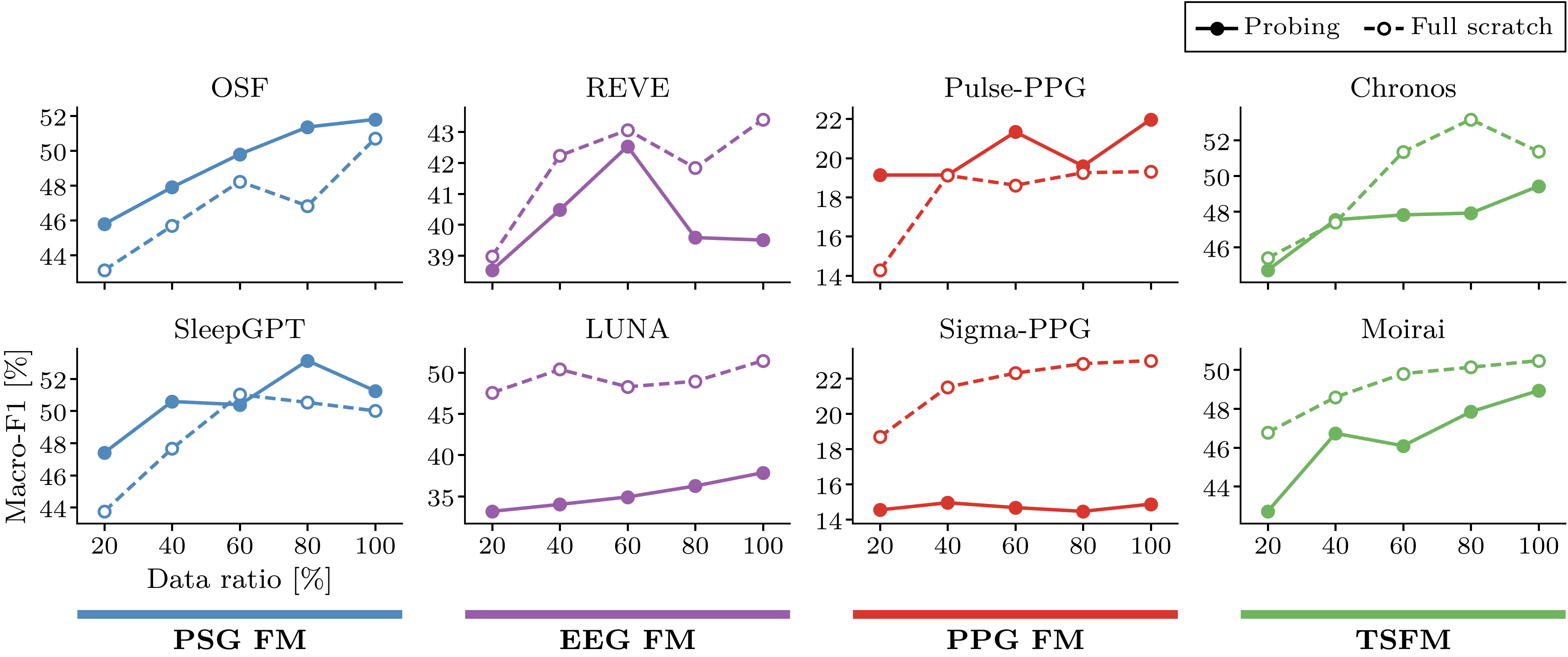}
    \caption{Effectiveness of large-scale physiological pretraining for wearable sleep staging. Macro-F1 scores are compared across different training data ratios (20–100\%) for foundation models from four categories: PSG FMs, EEG FMs, PPG FMs, and TSFMs. Solid lines indicate linear probing on pretrained representations, while dashed lines indicate training from scratch.}
    \label{fig:data_efficiency}
\end{figure*}

\paragraph{Model selection.}

To evaluate the applicability of physiological foundation models to wearable sleep staging, we selected 16 models spanning four categories: PSG FMs, EEG FMs, PPG FMs, and TSFMs. These models were selected based on their pretraining on at least one of the physiological modalities available in our wearable recordings: EEG, PPG, or acceleration.

\begin{itemize}
    \item \textbf{PSG FMs:}
    SleepFM~\cite{SleepFM},
    SleepGPT~\cite{SleepGPT},
    SleepMaMi~\cite{sleepmami},
    and OSF~\cite{osf}.

    \item \textbf{EEG FMs:}
    CBraMod~\cite{cbramod},
    REVE~\cite{reve},
    LaBraM~\cite{labram},
    and LUNA~\cite{luna}.

    \item \textbf{PPG FMs:}
    PaPaGei~\cite{papagei},
    Pulse-PPG~\cite{pulseppg},
    Sigma-PPG~\cite{sigmappg},
    and AnyPPG~\cite{anyppg}.

    \item \textbf{TSFMs:}
    MOMENT~\cite{moment},
    Chronos~\cite{chronos},
    Moirai~\cite{moirai},
    and TimesFM~\cite{timesfm}.
\end{itemize}

\begin{figure*}[t]
    \centering
    \includegraphics[width=0.9\linewidth]{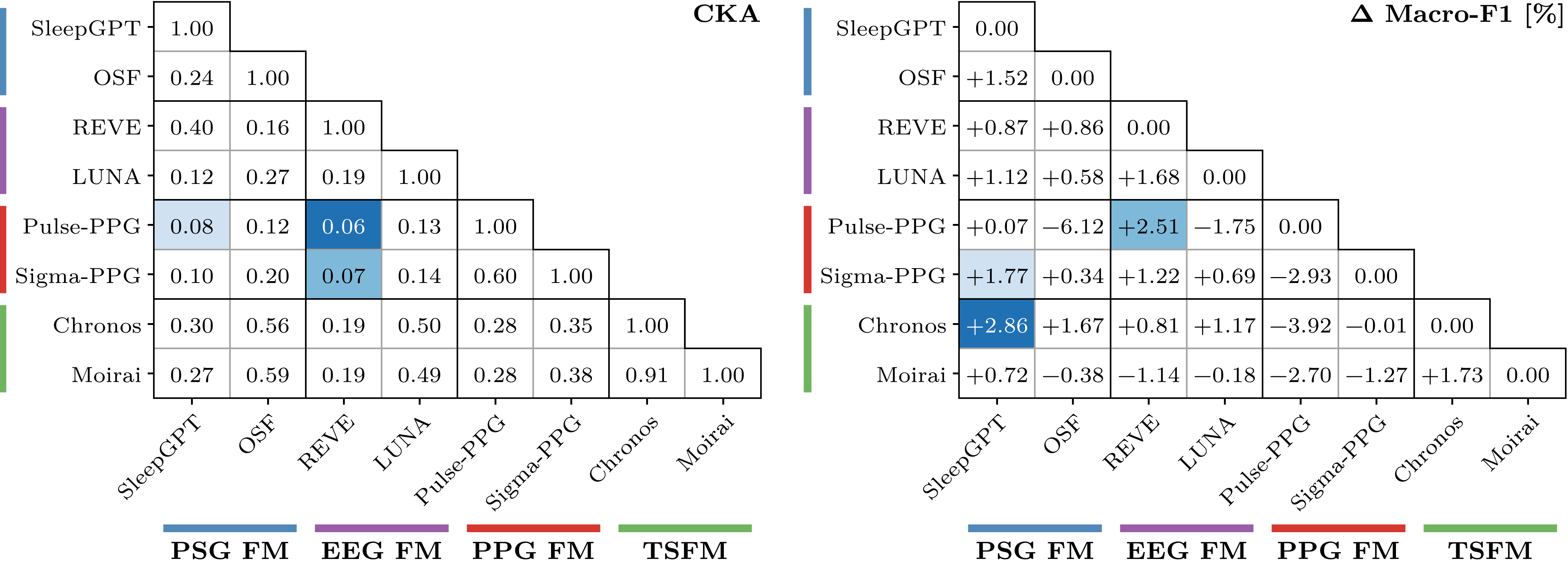}
    \caption{Representational similarity and performance gains from combining pretrained representations. The left matrix shows pairwise representational similarity measured by centered kernel alignment (CKA) across foundation models. The right matrix reports changes in macro-F1 scores ($\Delta$ Macro-F1) resulting from pairwise combinations of pretrained representations for wearable sleep staging. Blue shading highlights the lowest CKA values (left) and the largest performance gains (right).}
    \label{fig:cka_fusion}
\end{figure*}

\section{Results}

\subsection{Q1: Physiological FM Comparison}

To address Q1, we evaluated the transferability of physiological foundation models to wearable sleep staging through linear probing, as shown in Figure~\ref{fig:probing_model_comparison}. Each pretrained model was frozen, and a linear classifier was trained on the extracted wearable signal embeddings. Since the models differ in their pretraining modalities, we used EEG and acceleration for PSG FMs, EEG for EEG FMs, PPG for PPG FMs, and all three modalities for TSFMs. For TSFMs, a shared encoder was used to extract embeddings across modalities, as these models were pretrained on diverse time-series signals without modality-specific distinctions.

As shown in Figure~\ref{fig:probing_model_comparison}, the two best-performing models were both PSG FMs, with OSF and SleepGPT achieving macro-F1 scores of 51.79\% and 51.24\%, respectively. TSFMs also demonstrated competitive performance, with macro-F1 scores ranging from 46.28\% to 49.42\%. In contrast, EEG FMs and PPG FMs showed relatively limited decoding performance, ranging from 30.18\% to 39.50\% and from 13.20\% to 21.97\%, respectively. For reference, random prediction and inter-scorer agreement yielded macro-F1 scores of 17.24\% and 65.68\%, respectively. At the sleep-stage level, OSF achieved its highest F1 score for N2 (75.51\%) and its lowest for N1 (20.12\%).

These results suggest that PSG FMs, particularly OSF and SleepGPT, provide representations that transfer effectively to wearable sleep staging despite incomplete alignment in measurement modalities. TSFMs also showed competitive performance, even without sleep-specific pretraining. In contrast, EEG FMs and PPG FMs exhibited limited transferability. One possible explanation for the lower performance of EEG FMs is the mismatch between the dense electrode montages~\cite{nuwer2018} commonly used during pretraining and the sparse frontal EEG recordings available from wearable devices. Similarly, the limited performance of PPG FMs may reflect the difficulty of distinguishing fine-grained sleep stages from PPG, beyond coarse sleep–wake discrimination.

\subsection{Q2: Benefits of Large-Scale Pretraining}

To address Q2, we investigated whether large-scale pretraining of physiological foundation models yield representations that are difficult to learn from limited wearable sleep data alone. 
Specifically, we compared linear probing on pretrained representations with full-model training from scratch across varying amounts of training data. 
We varied the training data ratio from 20\% to 100\% in increments of 20\%, corresponding to nested subsets of 15, 29, 44, 58, and 72 participants. 
Figure~\ref{fig:data_efficiency} presents the results for the two best-performing models from each of the four FM categories identified in Q1.

As shown in Figure~\ref{fig:data_efficiency}, OSF and SleepGPT achieved macro-F1 scores of 45.78\% and 47.40\%, respectively, using only 20\% of the training data, compared with 51.79\% and 51.24\% when using the full dataset. 
Moreover, linear probing generally outperformed training from scratch across training data ratios for PSG FMs. 
However, this advantage was not consistently observed in other FM categories. 
Among EEG FMs, LUNA consistently performed better when trained from scratch, while REVE also favored scratch training at most data ratios. 
Similarly, Sigma-PPG, Chronos, and Moirai achieved higher performance with scratch training when using the full training dataset.

These findings suggest that large-scale pretraining of PSG FMs yields sleep-relevant representations that are difficult to learn from moderately sized wearable datasets alone.
Although other FM categories showed some transferability in Q1, their limited gains over scratch training suggest that sleep-specific pretraining may be key to realizing the added value of large-scale pretraining, regardless of modality.

\subsection{Q3: Representational Complementarity}

To address Q3, we examined the complementarity of pretrained  representations through pairwise representational similarity and feature fusion. Similarity was measured using linear centered kernel alignment (CKA)~\cite{cka} on frozen embeddings, computed separately for each participant and averaged across participants. For fusion, we concatenated embeddings from each model pair and trained a linear classifier, evaluating the change in macro-F1 relative to the better-performing individual model. Figure~\ref{fig:cka_fusion} presents the results for the same eight representative models as in Q2.

As shown in Figure~\ref{fig:cka_fusion}, representational similarity varied substantially across model pairs. 
Chronos and Moirai, both TSFMs, exhibited high similarity (CKA = 0.91), whereas REVE and Pulse-PPG from different FM categories showed minimal similarity (CKA = 0.06).
In terms of fusion performance, combining SleepGPT and Chronos yielded the largest improvement among the displayed pairs (+2.86 points), achieving a macro-F1 of 54.10\%. 
This exceeded the best individual model, OSF, by 2.31 points. 
However, fusion did not consistently improve performance, with only 66 of the 120 evaluated pairs outperforming their stronger constituent model. 
Moreover, low representational similarity did not necessarily correspond to greater fusion benefits. 
For example, combining OSF and Pulse-PPG reduced macro-F1 by 6.12 points despite their low similarity (CKA = 0.12).

\begin{figure}[t]
    \centering
    \includegraphics[width=\linewidth]{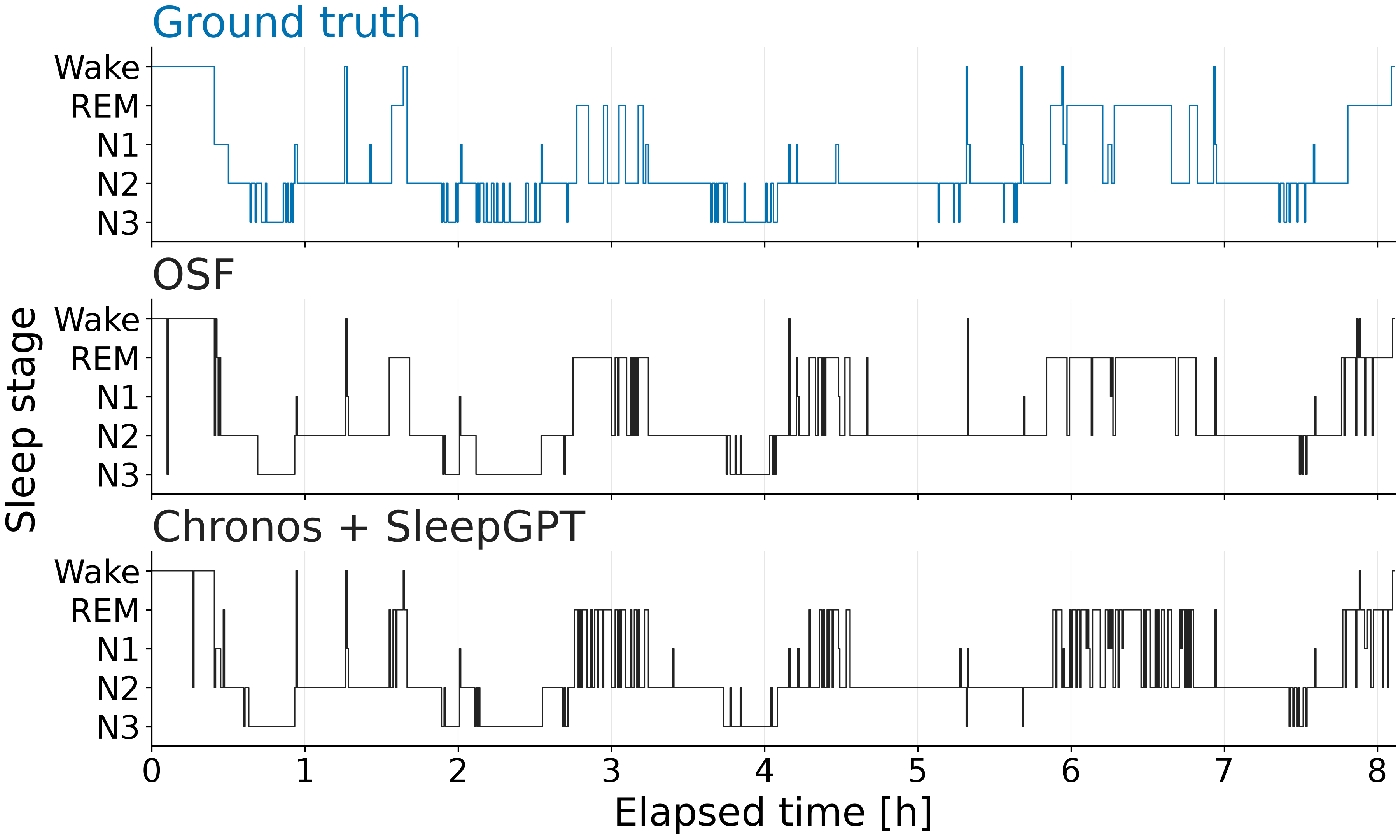}
    \caption{Qualitative comparison of sleep-stage predictions. Hypnograms from a representative participant show PSG-based ground truth (top), OSF (middle), and SleepGPT–Chronos fusion (bottom).}
    \label{fig:hypnograms}
\end{figure}

To further examine prediction characteristics, Figure~\ref{fig:hypnograms} compares the hypnograms predicted by OSF and SleepGPT–Chronos fusion with the ground-truth annotations. 
Both methods captured the overall sleep-stage patterns. 
However, OSF tended to produce smoother stage transitions than the ground truth, whereas SleepGPT–Chronos fusion captured some rapid transitions but also exhibited frequent short-term fluctuations.

Overall, these results suggest that combining pretrained representations can improve wearable sleep staging for certain model pairs. 
However, no systematic relationship between representational dissimilarity and fusion benefits was observed, indicating that low similarity alone does not necessarily imply complementary predictive information.

\section{Conclusion}

In this study, we systematically evaluated physiological foundation models for wearable sleep staging.
PSG FMs achieved the best performance and consistent gains over training from scratch despite incomplete modality alignment, while TSFMs remained competitive.
Combining selected representations further improved accuracy, motivating future work on more principled cross-modal fusion strategies.

\newpage
\bibliography{references}

\end{document}